%% file: acl_latex.tex
\documentclass[11pt]{article}

\usepackage[final]{acl}

\usepackage{times}
\usepackage{latexsym}

\usepackage[T1]{fontenc}

\usepackage[utf8]{inputenc}

\usepackage{microtype}

\usepackage{inconsolata}

\usepackage{graphicx}

\usepackage{pgfplots}
\usepackage{tikz}

\usepackage{tabularray}

\usepackage{longtable}
\usepackage{array}

\usepackage{tcolorbox}
\tcbuselibrary{skins, breakable}

\DefTblrTemplate{caption}{default}{%
    \hangindent=0pt
    \fontsize{10}{12}\selectfont
    \noindent Table\hspace{0.25em}\thetable:~\InsertTblrText{caption}\par
}
\DefTblrTemplate{note}{default}{%
    \MapTblrNotes{%
        \fontsize{10}{12}\selectfont
        \noindent\InsertTblrNoteTag\InsertTblrNoteText\par
    }%
}
\SetTblrTemplate{head}{empty}
\DefTblrTemplate{foot}{default}{%
    \medskip%
    \UseTblrTemplate{caption}{default}%
    \UseTblrTemplate{note}{default}%
    \vspace{-\parskip}%
}

\usepackage{fontspec}
\usepackage{polyglossia}
\usepackage{stackengine}

\setmainlanguage{english}
\setotherlanguage{maltese}
\setotherlanguage{russian}

\newfontfamily\cyrillicfont{Tinos-Regular.ttf}[
    Script=Cyrillic,
    BoldFont = Tinos-Bold.ttf,
    ItalicFont = Tinos-Italic.ttf,
    BoldItalicFont = Tinos-BoldItalic.ttf
]

\title{Beyond Task-Based Data for Low-Resource Languages:\\Language Adaptation of LLMs for Maltese}

\newcommand*{\authormark}[1][*]{\textsuperscript{#1}}
\author{
    Kurt Micallef\authormark[1,2]\\
    \texttt{kurt.micallef@tu-darmstadt.de}\\\And
    Gabriel Hili\authormark[1]\\
    \texttt{gabriel.hili@um.edu.mt}\\\AND
    Claudia Borg\authormark[1]\\
    \texttt{claudia.borg@um.edu.mt}\\\And
    Albert Gatt\authormark[3]\\
    \texttt{a.gatt@uu.nl}\\
    \AND %
    {\normalfont\authormark[1]Department of Artificial Intelligence, University of Malta}\\
    {\normalfont\authormark[2]Ubiquitous Knowledge Processing Lab (UKP Lab),\\Department of Computer Science, Technnical University of Darmstadt}\\
    {\normalfont\authormark[3]Information and Computing Sciences, Utrecht University}\\
}

\author{
    Kurt Micallef\authormark[1,2]\\
    \texttt{kurt.micallef@tu-darmstadt.de}\\\And
    Gabriel Hili\authormark[1]\\
    \texttt{gabriel.hili@um.edu.mt}\\\AND
    Claudia Borg\authormark[1]\\
    \texttt{claudia.borg@um.edu.mt}\\\And
    Albert Gatt\authormark[3]\\
    \texttt{a.gatt@uu.nl}
    \AND %
    \normalfont\authormark[1]Department of Artificial Intelligence, University of Malta\\
    \normalfont\authormark[2]Ubiquitous Knowledge Processing Lab (UKP Lab),\\Department of Computer Science, Technnical University of Darmstadt\\
    \normalfont\authormark[3]Information and Computing Sciences, Utrecht University\\
}

\begin{document}
\maketitle
\begin{abstract}
While Large Language Models (LLMs) have made steady progress, many languages still lack adequate support.
Language adaptation is a common strategy for further training models on language-specific data to improve performance.
However, for low-resource languages, this endeavour can be challenging due to limited data and compute.
In this paper, we study LLM language adaptation for Maltese.
We explore different language adaptation strategies using pre-training and instruction-tuning data on different base models.
As part of this work, we curate Korpus Malti v4.3, the largest Maltese-specific corpus, approaching 1 billion tokens.
We also create two instruction-tuning datasets: one based on publicly available Maltese labelled datasets from MELABench and one on open-ended English instruction-answer pairs from Alpaca that we machine-translate.
Our task-based evaluation shows that continued training on specific datasets yields substantial improvements relative to the base models.
A complementary preference evaluation using LLM-as-a-judge and human raters highlights that instruction-tuning on a broader mixture of datasets produces substantially better responses, despite sacrificing a few percentage points on task-based benchmarks, and approaches closed-source model performance.
These findings demonstrate that carefully curated data can substantially improve LLM performance for low-resource languages, even under resource constraints.
\end{abstract}

\newcommand{\nlu}{NLU}
\newcommand{\nlg}{NLG}

\section{Introduction}
\label{section:introduction}

Large Language Models (LLMs) have demonstrated remarkable performance and generalisation capabilities across a wide range of tasks \cite{brown-etal-2020-gpt3}.
However, these advances are not distributed evenly across languages.
While performance in English is consistently strong, many other languages show significant degradation, particularly those with limited digital resources \cite{ahuja-etal-2023-mega, khanna-etal-2025-invisible, lupascu-etal-2026-multimodal}.

Low-resource languages are disproportionately affected by this imbalance.
The primary cause lies in the composition of pre-training corpora: large-scale LLMs are trained on vast quantities of data that overwhelmingly represent high-resource languages.
As a result, languages with limited online presence or standardised corpora receive minimal to no exposure during training.

Multilingual models offer a partial solution.
These models have shared representations across languages, in principle allowing knowledge acquired in high-resource settings to benefit related or typologically similar languages (\citealp{wu-dredze-2019-beto, martinez-garcia-etal-2021-evaluating, de-vries-etal-2022-make}; inter alia).
Although these models yield measurable improvements, their effectiveness diminishes for languages that are typologically distant from dominant training languages or that lack sufficient representation to establish strong shared embeddings \cite{asai-etal-2024-buffet, ahuja-etal-2023-mega}.
Consequently, cross-lingual transfer alone often fails to close the performance gap for severely low-resourced languages.

While training language-specific models can be an option, it is often infeasible due to data scarcity.
Language adaptation offers a promising middle ground, where an existing model is further trained on data from the target language \cite{chau-etal-2020-parsing}.
This approach exploits a reasonably strong base model and specialises the language representation for a target language.

In this work, we investigate language adaptation for Maltese, an EU language that ranks among the lowest in terms of available resources~\cite{rosner-borg-2022-ele} and remains underserved by publicly available LLMs~\cite{micallef-borg-2025-melabenchv1}.
Linguistically, Maltese is also an interesting case study due to its Semitic base, Latin-based script, and significant influence from Romance languages.
By focusing on Maltese as a case study, we aim to better understand the challenges of adapting LLMs to low-resource languages and to study language adaptation for Maltese with linguistically targeted efforts.
Concretely, our contributions include:
\begin{enumerate}
    \item An expanded 920M-token version of Korpus Malti (v4.3) with extensive filtering and normalisation;\footnote{
    \url{https://huggingface.co/datasets/MLRS/korpus_malti} \texttt{4.3.0}
    }
    \item New instruction-tuning datasets, constructed from: (i) prior labelled Maltese data from MELABench \cite{micallef-borg-2025-melabenchv1}\footnote{
    \url{https://huggingface.co/datasets/MLRS/MELABench}
    } and (ii) open-ended instructions in English from Alpaca \cite{taori-etal-2023-alpaca} machine translated into Maltese;\footnote{
    \url{https://huggingface.co/datasets/MLRS/Alpaca_Maltese}
    }
    \item A set of language adaptation experiments analysing the effect of different data sources (unlabelled corpora vs labelled datasets) and different model architectures (encoder-decoder vs decoder-only);
    \item A collection of models adapted to Maltese;\footnote{
    \url{https://huggingface.co/collections/MLRS/maltese-language-adaptation-models}
    }
    \item A dual evaluation using a task-based benchmark and the first preference-based assessment for Maltese using LLM and human judges, revealing important trade-offs in model performance across the two evaluation paradigms.
\end{enumerate}

We make all the code,\footnote{
\url{https://github.com/MLRS/maltese_language_adaptation}.
} data, and models publicly available to facilitate future research in the area.

\section{Related Work}
\label{section:related_work}

Continual training is a common approach for adapting a language model, leveraging the base model's strong capabilities.
This idea was initially applied for domain adaptation \cite{han-eisenstein-2019-unsupervised, gururangan-etal-2020-dont, guo-etal-2025-efficient-domain, lu-etal-2025-domain} to specialise models in specific domains such as financial~\cite{araci-2019-finbert} or biomedical~\cite{lee-etal-2019-biobert} domains.
Subsequent work drew inspiration from this and adapted models to specific languages not seen during pre-training by exploiting models' cross-lingual transfer capabilities \cite{chau-etal-2020-parsing, muller-etal-2021-unseen}.

Various works apply continual training of contemporary LLMs for language adaptation, such as LLaMA to Turkish \cite{toraman-2024-adapting}, LLaMA and GPT-J to Portuguese \cite{pires-etal-2023-sabia}, Llama 2 to Basque \cite{etxaniz-etal-2024-latxa}, Llama 2 to Persian \cite{mahdizadeh-sani-etal-2025-extending}, and Cerebras-GPT and BLOOM to Spanish and Catalan \cite{da-dalt-etal-2024-flor}.
Most of these works perform language adaptation using English-centric models (e.g. Llama).
\citet{nag-etal-2025-efficient} study language adaptation of Llama 3 for 9 Indian languages using at most 100K sentences obtained through a data quality filtering pipeline.
\citet{khade-etal-2025-challenges} apply continued instruction-tuning for Marathi and find that adapted models perform worse on automatic evaluation but better with human evaluation.
\citet{toukmaji-flanigan-2025-prompt} study language adaptation of several English-centric models (Llama 2, MPT, and Phi-2) for a diverse set of low-resource languages with at most 25M pre-training tokens and 5K instruction-tuning instances, finding that performance is worse than few-shot prompting \cite{toukmaji-flanigan-2025-prompt}.

Several of these works also include a portion of English data to mitigate against ``catastrophic forgetting'' of the model's prior knowledge.
\citet{da-dalt-etal-2024-flor} and \citet{etxaniz-etal-2024-latxa} include $\sim$4B and $\sim$0.9B English tokens, respectively, which amounts to $\sim$16\% of the entire training corpus.
\citet{elhady-etal-2025-emergent} find that the inclusion of English pre-training data is crucial due to a more regularised parameter shift.
With only 30K sentences in a given target language, \citet{nag-etal-2025-efficient} find that an additional 20K English sentences helps improve performance for some of the languages considered.
\citet{ibrahim-etal-2024-simple} find that including English data during German language adaptation mitigates against catastrophic forgetting on English tasks.
Similarly, \citet{gogoulou-etal-2024-continual} find that catastrophic forgetting on English is reduced for languages with a higher proportion of English data contamination.
Although substantial evidence shows the importance of mitigating catastrophic forgetting through data replay, both the model's training data mixture and the resources available in the target language contribute to the effectiveness of language adaptation.

Catastrophic forgetting is particularly important to consider with instruction-tuned models, since language adaptation risks losing the model's instruction-following capabilities.
\citet{yong-etal-2023-bloom} observe performance degradation when carrying out language adaptation of BLOOM solely on target-language data.
\citet{sainz-etal-2025-instructing} observe that applying continued training on pre-training and instruction-tuning data jointly yields similar results to applying them sequentially.
They further show that this strategy works well on instruction-tuned models, since stronger models are used and they are adapted with more diverse data in the target language \cite{sainz-etal-2025-instructing}.
We also experiment with this joint training policy in our setup, but while \citet{sainz-etal-2025-instructing} use instruction-tuning data generated directly from an LLM in their target language, our instruction-tuning datasets come from Maltese task-based datasets or open-ended datasets in English, which we machine-translate into Maltese.

\section{Data}
\label{section:data}

This section describes the data used to train our models.
Section~\ref{section:data_pt} provides an overview of our pre-training data, including the extensive data curation.
Section~\ref{section:data_it} presents the instruction-tuning data.

\subsection{Pre-Training Corpora}
\label{section:data_pt}

\paragraph{Sources}

Our primary pre-training resource is Korpus Malti v4.2 \cite{micallef-etal-2022-pre}, the largest corpus specifically curated for Maltese.
In addition, we also use other data sources, including smaller Maltese corpora and larger multilingual corpora.
A description of the different data sources follows.

\begin{itemize}\itemsep0em

\item\textbf{Korpus Malti v4.2}:
The latest publicly available version of the corpus, at the time of writing.
This includes data from \citet{micallef-etal-2022-pre} and additional data collected since its initial release, standing at 475M tokens.
The corpus was collected from specific targeted sources identified in advance as providing authentic (i.e. non-synthetic) Maltese data, and it is organised into 19 subsets based on data provenance.

\item\textbf{Korpus Malti Mitkellem}:
This data diversifies the pre-training data, as it includes spoken Maltese \cite{vella-etal-2024-towards}.
We discard the audio and use only the transcriptions.
In addition, the data contains annotations marking various spoken features, which are also removed.

\item\textbf{Fine Data}:
In addition to Maltese-specific corpora, we make use of multilingual corpora that include Maltese data,
Specifically, we use the \textbf{FineWeb2} \cite{penedo-etal-2025-fineweb2} and \textbf{FinePDFs} \cite{kydlicek-etal-2025-finepdfs}, which are large scale corpora based on CommonCrawl\footnote{
\url{https://www.commoncrawl.org/}} for webpages and PDF files, respectively.
These corpora are extensively filtered, cleaned, and automatically partitioned into language subsets using automatic language classifiers.
We use the Maltese (\texttt{mlt\_Latn}) portion of this data for this work.
However, these data sources are noisy, particularly for low-resource languages, as they also contain low-quality machine-generated texts, or worse, data not in the target language \cite{kreutzer-etal-2022-quality, thompson-etal-2024-shocking, van-noord-etal-2024-language}.
Hence, we perform additional data filtering by manually verifying the data and its source.
Documents are grouped by domain (the base URL) and are reviewed by the authors of this paper, who are native Maltese speakers, to remove documents from domains whose content is not fluent or is machine-translated.
The data that is kept largely originates from Maltese, European, or Australian entities that are either native speakers or have used human translators.
Since this process is time-consuming, the long tail of less-frequent domains (>10 documents for FineWeb and >5 documents for FinePDFs) is dropped without review.
Table~\ref{table:finedata} provides statistics for this filtering process.
Only $\sim$28\% of the reviewed domains are retained for FineWeb2, highlighting the prevalence of low-quality web data, while $\sim$96\% of the documents are retained for FinePDFs.

\end{itemize}

\input{tables/finedata}

\paragraph{Normalisation}

\newfontfamily\diacriticfont{NotoSerif-Regular.ttf}
\newcommand{\combiningdot}{{\diacriticfont\char"25CC\char"0307}}

The data is passed through a normalisation pipeline to address common issues.
First, Unicode NFC normalisation is applied, which standardises combining characters into a single Unicode character.
For instance, the Maltese character \textit{\textmaltese{ċ}} would be normalised to a single Unicode character in cases where this is represented by two Unicode characters \textit{c} and \textit{\combiningdot} (Unicode character U+02D9).
Second, we empirically observed instances in which characters commonly used in Maltese orthography were incorrectly rendered and replaced with arbitrary characters, as shown in Table~\ref{table:corpus_normalisation}.
Since some of these characters can be used correctly in certain contexts, simple character substitutions might introduce new errors.
Hence, we apply substitutions only when they appear in a word list generated from Korpus Malti v4.2 with a frequency of at least 100, reducing the likelihood of introducing noise.
Across all Maltese corpora, 497,177 words were modified with one or more of these heuristic substitutions ($\sim$5\% of all words), covering 16,440 unique cases.
We release this code as part of the \texttt{malti} library.\footnote{
\url{https://github.com/MLRS/malti}; \texttt{malti.normalisation.normalise}.
}

\input{tables/corpus_normalisation}

\paragraph{Deduplication}

All deduplication is performed using Onion \cite{pomikalek-2011-onion}.
Korpus Malti Mitkellem is deduplicated with an overlap of 30\% based on 10-gram counts.\footnote{
We choose this low tolerance threshold empirically to minimise duplicates, as some documents overlap when different speakers read the same content.
}
The other corpora are otherwise already deduplicated.
However, since they were collected independently, some overlap is expected.
Hence, Korpus Malti Mitkellem, FineWeb2, and FinePDFs are further deduplicated against Korpus Malti v4.2.
The filtered corpora are then combined, giving a unified corpus of 920 million tokens, as shown in Table~\ref{table:deduplication}.
This effort effectively doubles the corpus size, bringing it closer to 1 billion tokens while maintaining the high-quality standard set in Korpus Malti.

\input{tables/deduplication}

\paragraph{Resampling}

A major issue is skewness toward certain domains \cite{micallef-etal-2022-pre, micallef-borg-2025-melabenchv1}, which may impact the fluency and naturalness of generated texts \cite{guo-etal-2025-large}.
EU sources account for $\sim$47\% of Korpus Malti v4.2 \cite{micallef-etal-2022-pre}, and we expect similar skewness in Fine Data.
To counteract this, we resample the data to achieve a better balance across the different domains.
This is inspired by multilingual model pre-training approaches which balance data from different languages \cite{conneau-etal-2020-unsupervised, imanigooghari-etal-2023-glot500}.\footnote{
Our approach exploits the data provenance metadata, which is a weak signal for the domain.
Hence, our resampling is more analogous to resampling based on language ID metadata as opposed to approaches that resample based on the actual text \cite{xie-etal-2023-doremi, xie-etal-2023-resampling}.
}
This process follows three broad steps: Fine Data redistribution, truncation, and the actual resampling.
This process is based on the subsets defined in Korpus Malti.
\\
The starting point is Korpus Malti v4.2, which consists of 470M tokens.
First, we include Korpus Malti Mitkellem as an additional \texttt{kmm} subset, while Fine Data is sorted into the different Korpus Malti subsets by recursively matching the base URLs found in the metadata.
In total, $\sim$48\% of the curated Fine Data tokens are distributed across the Korpus Malti subsets, with the remaining documents kept in a separate \texttt{finedata} subset.
This results in a total of 920M tokens.
Second, we truncate some subsets due to persistent skewness still prevalent in certain domains before proceeding to the resampling process.
We truncate the largest four subsets -- \texttt{court}, \texttt{eu\_docs}, \texttt{law\_eu}, and \texttt{parliament} -- to the same size as the next largest subset -- \texttt{press\_mt}.
Moreover, for \texttt{finedata} we drop any data with a \url{europea.eu} base URL.\footnote{
Many documents in \texttt{eu\_docs}, \texttt{law\_eu}, and \texttt{press\_eu} have this base URL, but we could not deterministically sort them into one of these subsets.
}
This accounts for 64\% of the tokens in the remaining \texttt{finedata} subset. We do this to reduce the skewness towards EU data in the data mixture.
This brings the corpus to 515M tokens.
Finally, following \citet{conneau-etal-2020-unsupervised}, we resample the 21 subsets using a multinomial distribution with $\alpha=0.3$.
We do not include \texttt{finedata} in the resampling process since it remains the largest subset.

The truncation and resampling are carried out at the sentence level.
Each subset is truncated up to the number of sentences in \texttt{press\_mt} and resampled as whole sentences.
After this procedure, the data is combined and shuffled, yielding a corpus of 500M tokens across 21M sentences.
Although this yields a smaller corpus than the 920M-token version, we believe that better domain redistribution will yield a stronger model.
We release the combined corpora (before and after resampling/truncation) as Korpus Malti v4.3.
Appendix~\ref{appendix:korpus_malti} provides further details and statistics.

\paragraph{English Data}

To mitigate catastrophic forgetting, a small portion of English data is also included.
This is sourced from \textbf{FineWeb} \cite{penedo-etal-2024-fineweb}, which follows a similar pipeline as the aforementioned FineData corpora.
163,010 documents are sampled, containing a total of 96,176,871 tokens from 5,155,871 sentences.
When combined with the Maltese corpora, the English tokens make up a total of 16\% of the entire 596M corpus.

\subsection{Instruction-Tuning Data}
\label{section:data_it}

For instruction-tuning, we use the following sources.

\paragraph{MELABench}
This is a collection of datasets encompassing 11 discriminative (\nlu{}) and generative (\nlg{}) tasks \cite{micallef-borg-2025-melabenchv1}.
Each dataset is transformed into text format using the zero-shot English prompt templates defined in \citet{micallef-borg-2025-melabenchv1}.\footnote{
We do not use the Maltese prompt since \citet{micallef-borg-2025-melabenchv1} find that performance degrades with this prompt.
}
An input sequence consists of the source text formatted with an instruction describing the task, paired with an output sequence as a textual label (for \nlu{}) or a target text (\nlg{}).
From the MELABench tasks, we omit Belebele, Flores-200, and EUR-Lex-Sum.
Belebele and Flores-200 are not used for instruction-tuning since no training set is available for these tasks.
EUR-Lex-Sum is omitted due to its extremely long sequences, most of which would end up being truncated when training.
The combined instruction-tuning dataset covers 8 tasks and contains 111,454 training set instances.

\paragraph{Alpaca}
This is a dataset of $\sim$52K instruction-answer pairs that was originally generated using GPT 3 (\texttt{text-davinci-003}) \cite{taori-etal-2023-alpaca}.
Specifically, we use a cleaned version of the original dataset that filters out hallucinations, empty responses, and refusals, amongst others.\footnote{
\url{https://huggingface.co/datasets/yahma/alpaca-cleaned}
}
The generated data was not tied to a specific task, and its open-ended nature therefore provides better generalisability.
Since this data was constructed in English, we machine-translate it to Maltese using GPT 5.5 (\texttt{2026-04-24}) \cite{openai-2026-gpt5}.
We selected the model empirically based on a small pilot and chose the system that maximises quality from a native speaker's perspective.
We provide the model with individual instruction-answer pairs and prompt it to translate both into Maltese.
We conduct a qualitative analysis of the produced data and note that while the overall quality is high, the data contains issues related to grammar and unnaturalness, as well as a few cases related to task solvability.
Appendix~\ref{appendix:alpaca} provides further details on the process, costs, and analysis.

\section{Experimental Setup}
\label{section:setup}

\newcommand{\corpus}{Corpus}
\newcommand{\melabench}{MELABench}
\newcommand{\alpaca}{Alpaca}
\newcommand{\instructall}{\melabench{} + \alpaca{}}
\newcommand{\joint}{\melabench{} + \alpaca{} + \corpus{}}

\newcommand{\aya}{Aya-101}
\newcommand{\llama}{Llama 3 Instruct 8B}
\newcommand{\qwen}{Qwen3.5 9B}
\newcommand{\qwensmall}{Qwen3.5 4B}
\newcommand{\qwentiny}{Qwen3.5 0.8B}
\newcommand{\gptnano}{GPT-5 Nano}
\newcommand{\gptsol}{GPT-5.6 Sol}

The goal of our experiments is to explore different data mixtures to adapt LLMs to Maltese.
We experiment with the encoder-decoder \aya{} (13B) \cite{ustun-etal-2024-aya} and the decoder-only \llama{} \cite{grattafiori-etal-2024-llama3}.
This decision follows \citet{micallef-borg-2025-melabenchv1}, who report high performance on MELABench with these two models
We additionally experiment with the newer decoder-only \qwen{}, 4B, and 0.8B \cite{qwen-2026-qwen3.5}.
Our model choices enable systematic comparisons across different model families.

These models are then further trained using the data sources described in Section~\ref{section:data}.
We consider the following data mixtures:

\begin{itemize}\itemsep0em

    \item\textbf{\melabench{}}:
    MELABench training data only, formatted with the English prompt templates.
    
    \item\textbf{\instructall{}}:
    Using all the instruction-tuning data considered in this work, by shuffling MELABench and Alpaca together.
    In terms of number of instances, the resulting ratio between Alpaca and MELABench is 1:$\sim$2.2.
    
    \item\textbf{\joint{}}:
    All the data considered in this work, including both instruction-tuning datasets and the combined 596M corpus.
    Individual sentences from the corpora are considered as separate training instances.
    The instruction-tuning data makes up $\sim$9.64\% of the total amount of data in this mixture in terms of tokens.

\end{itemize}

\llama{} and \qwen{} are trained using the Causal Language Modelling (CLM) objective.
When training on instruction-tuning data, the model receives the prompt as context, and computes the loss only on the target sequence.
For \aya{}, the prompt and completion sequences from instruction-tuning datasets are passed through the encoder and decoder, respectively.
When given corpus sentences, we use the span corruption objective originally used to pre-train the model \cite{raffel-etal-2020-t5, xue-etal-2021-mt5}, with the same noise density of 15\%.
For \llama{} and \qwen{}, we also format instruction-tuning instances with the same chat template used to train the model itself, while for \aya{} no chat template was used since it was not trained with one.
Instances from the corpora are left as is.

To ease computational requirements, we use half-precision (\texttt{bfloat16}) and LoRA \cite{hu-etal-2022-lora} with a rank of $8$, $\alpha=32$, and a dropout of $0.05$.
A learning rate of 3e-4 is used, with a warmup for the first 10\% steps and a linear decay for the remaining steps.
We use packing to improve throughput per batch.
This merges shorter sequences and reduces the need for excessive padding tokens \cite{raffel-etal-2020-t5}.
We use a maximum sequence length of 4096 for decoder-only models.
For the encoder-decoder model, the sequence length of both the encoder and decoder is set to 2048.\footnote{
With pre-training data, the decoder sequence length is 443 tokens, accounting for 15\% of the encoder tokens.
}
For instruction-tuning data, prompt and completion sequences are truncated to a maximum of 2048 tokens each, resulting in a maximum sequence length of 4096.
We use a batch size of 16 and apply gradient accumulation as needed when memory is insufficient.
All training processes are performed for one epoch.
Experiments are performed using \texttt{transformers} \cite{wolf-etal-2020-transformers}, \texttt{trl} \cite{vonwerra-etal-2022-trl}, and \texttt{peft} \cite{mangrulkar-etal-2022-peft}.
Models are trained on two NVIDIA RTX Pro 6000 GPUs using native PyTorch DDP for \aya{} and DeepSpeed \cite{ren-etal-2021-deepspeed-zero3} for \llama{} and \qwen{}.

In addition, we prompt a number of closed-source models as an additional comparison point.
We consider \gptnano{} and \gptsol{} \cite{openai-2026-gpt5} in this work.

\section{Benchmark Evaluation}
\label{section:benchmark}

\subsection{Setup}

Our main evaluation covers the MELABench tasks, including those excluded from the training data (see Section~\ref{section:data_it}).
We follow the setup of \citet{micallef-borg-2025-melabenchv1} using the zero-shot v1.0 English prompt templates defined using LM Evaluation Harness \cite{gao-etal-2023-lmevalharness}.
For \nlu{} tasks, the log-likelihood of generating the label given the prompt is used, while for \nlg{} tasks we simply use the generated text.
For GPT models, we extract labels from the generated output since the API does not provide access to log-likelihoods.
We also add explicit instructions so that the model only returns the label(s).
The full prompt templates are provided in Appendix \ref{appendix:benchmark_evalutation}.

\subsection{Results}

Table~\ref{table:results} shows the results for all models.
We focus here on the scores for \nlu{} tasks, \nlg{} tasks, and overall.
Appendix~\ref{appendix:benchmark_evalutation} provides the results for the individual tasks.

Comparing base models, \aya{} performs much better than \llama{}, consistent with \citet{micallef-borg-2025-melabenchv1}.
Closed-source models perform better than both open-source base models, with \gptsol{} achieving significantly higher scores.
With further training, we see better scores over the respective models in all cases.

\input{tables/results}

\begin{figure}
    \centering
    \includegraphics[width=\linewidth]{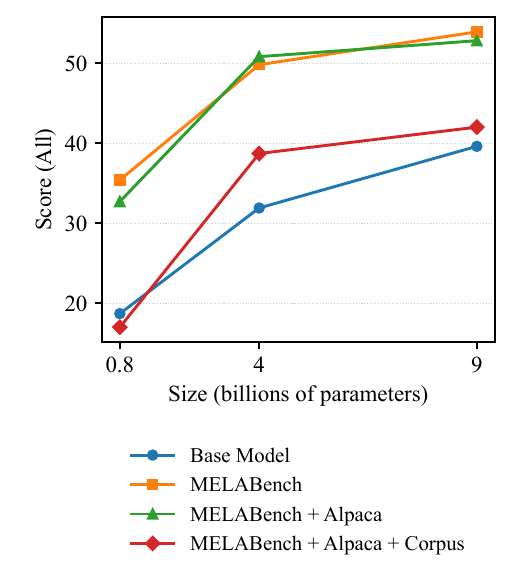}
    \caption{MELABench results with different Qwen3.5 sizes under various language adaptation strategies.}
    \label{figure:model_sizes}
\end{figure}

\paragraph{Larger data quantity is not as effective}
Language adaptation with corpus data seems to be less effective, despite including more Maltese data.
However, results still show an improvement over base models, diverging from those of \citet{yong-etal-2023-bloom} who find that instruction-tuning on a single language negatively impacts downstream task performance.
This also contrasts with findings from \citet{sainz-etal-2025-instructing}, who find that training jointly on pre-training and instruction-tuning data yields better results than training on only instruction-tuning data.
However, our setup differs in that they are using data self-generated by the base model, whereas we use a composition of curated data and data distilled from more capable models.

\paragraph{Targeted instruction-tuning adaptation is more effective}
Models adapted with \melabench{} data achieve higher overall scores on MELABench.
However, this is probably because the training data used is in the same distribution as the benchmark data, and results are inconsistent for the tasks which we did not explicitly train on (Tables\ref{table:results_nlu}-\ref{table:results_nlg}).
We examine this further in Section~\ref{section:preferences}.
We also note that \llama{} obtains the highest \nlg{} score when adapted with \instructall{}.
Models adapted with both instruction-tuning datasets achieve similar performance.
Indeed, \aya{} and \llama{} adapted with instruction-tuning data perform similarly to each other, despite the initial gap in performance for the base models.
On the other hand, the newer \qwen{} yields a better performance by $\sim$5\ points compared to the other models, despite the base model initially performing worse than \aya{}.

\paragraph{Model scale}
Figure~\ref{figure:model_sizes} shows the results for Qwen3.5 at different sizes.
Overall, the improvements are almost uniform across different model sizes.
The only exception is \joint{}, which initially gives a slight degradation over the base model at the smallest size.

\paragraph{Closing the gap with closed-source models}
All adapted models except \llama{} and \qwen{} with \joint{} achieve better overall performance than \gptnano{}, but only \aya{} and \qwen{} get better scores on \nlg{} tasks.
While \gptsol{} is the strongest model on all fronts, the performance gap is reduced.
This result is particularly encouraging given that the open-weight models considered here are relatively small.
We hypothesise that applying our methodology to larger open-weight models would further reduce the performance gap, though this remains to be validated experimentally.

\section{Preference Evaluation}
\label{section:preferences}

\subsection{Setup}

We evaluate on the Maltese portion of CLaS-Bench \cite{gurgurov-etal-2026-clas}, a benchmark of 70 open-ended questions sampled from Vicuna \cite{chiang-etal-2023-vicuna} and manually translated.
For each of the 70 questions, we prompt LLMs and collect their outputs.
We focus this study on a subset of 8 LLMs, including two variants from each model family based on the MELABench performance.

To evaluate the outputs, we organise the data for pairwise comparisons.
For each question, we enumerate all pairs of model outputs and present them to a judge, who assigns a preference for model A, model B, or a tie.
The two outputs in each comparison are randomly ordered to mitigate positional bias \cite{ko-etal-2020-look}.
We report pairwise win rate, counting a tie as a 0.5 win.

We use \gptsol{} as an LLM-as-a-judge \cite{zheng-etal-2023-judging, chiang-etal-2024-arena} to score all 70 questions.
We complement the automatic evaluation with human annotations to mitigate potential self-preference bias \cite[since \gptsol{} is one of the LLMs being evaluated; cf.][]{panickssery-etal-2024-evaluators} and to assess agreement with human judgment.
In total, we have four human judges, comprising three of the authors and a fourth, independent judge.
All are native Maltese speakers and highly fluent in English.
To estimate inter-annotator agreement, all four human judges independently annotate the output pairs from three questions (84 pairwise comparisons).
We follow \citet{haldar-hockenmaier-2025-rating} and compute ordinal Krippendorff's Alpha, obtaining a moderate agreement with a value of $0.72$.

Each human judge labels 7 other questions that are not seen by other raters, bringing the total number of annotated questions to 31.
We then aggregate the human labels, resolving overlapping judgments by majority vote and falling back to a tie when no consensus is reached.
We compute LLM--human agreement using ordinal Krippendorff's Alpha in the same manner, obtaining a value of $0.73$, similar to the inter-annotator agreement.

\subsection{Results}

Table~\ref{table:preferences} reports the win rates obtained using both the LLM judge and human judges.
The rankings show a clear preference for \gptsol{}.
After \gptsol{}, \qwen{} \instructall{} achieves the next best win rate, surpassing all other models as well as \gptnano{}.
The difference between \qwen{} and \gptsol{} is 25.5\% with the LLM judge but only 8.7\% with human judgement, and may reflect some self-preference bias.

\input{tables/preferences}

Among the \aya{} models, the adapted variant is slightly preferred over the base model, but all other models generally obtain better win rates.
A more striking finding is the difference between the two adapted \llama{} and \qwen{} models, where including \alpaca{} yields significantly higher win rates.
Under LLM judgement, \llama{} \melabench{} achieves slightly higher win rates than the \aya{} models.
However, under human evaluation, it performs worse than both \aya{} models.
In contrast, \qwen{} \instructall{} attains significantly better win rates than the other open-source models shown here.

Consistent with the task-based evaluation in Section~\ref{section:benchmark}, these results underscore the importance of language adaptation, while also demonstrating that its benefit is not universal.
They further highlight the value of utilising diverse open-ended instruction-tuning data.
Moreover, the comparison between task-based and preference-based evaluations suggests that the magnitude of performance differences can vary considerably across evaluation methodologies.
In particular, results for \llama{} and \qwen{} adapted with \instructall{} indicate that sacrificing a few percentage points on MELABench yields outputs judged to be substantially better by both LLM and human evaluators.
Finally, the results for \qwen{} \instructall{} emphasise the capabilities of small open-source models, and how targeted language adaptation efforts can close the gap with closed-source models.

\section{Conclusions and Future Work}
\label{section:conclusion}

In this work, we presented a series of language adaptation experiments of LLMs for Maltese, a low-resource language, while investigating a variety of data mixtures.
Through this, we built several datasets.
First, we presented the largest curated corpus to date for Maltese, approaching one billion tokens.
We highlight data quality issues in open web corpora, which disproportionately affect low-resource languages like Maltese, and address this through extensive filtering via human verification and automated post-processing cleanup.
Second, we machine-translated Alpaca to Maltese, providing valuable open-ended instruction-tuning data to complement existing task-based resources.
By exploring different data mixtures, we further trained open-source models and achieved improved results over the base models, closing the gap with closed-source models.
We make all of these resources publicly available to promote further research in Maltese NLP.

Our evaluation using task-based benchmarking and open-ended preference judgements reveals various interesting findings.
First, while all adapted models achieved significantly improved benchmark results, the better approach remains using targeted instruction-tuning datasets.
Second, training on open-ended instruction-tuning datasets produces models that align better with speaker preferences beyond task-based performance.

As our models close the gap with closed-source frontier models, we hope that future work continues in this vein and improves open-source models for low-resource languages.
As models become more capable at data generation, this will also enable more creative ways to generate synthetic training data, which could be particularly useful for low-resource languages \cite{pecher-etal-2026-better}.
Moreover, including data from languages related to Maltese, such as Arabic and Italian, would be an interesting way to explore cross-lingual transfer in tandem with language adaptation.

\section{Limitations}
\label{section:limitations}

Our approach has several limitations.
First, the models we considered in this study are relatively small in size (at most 13 billion parameters), reflecting our computational constraints.
Second, our evaluation is limited in two ways: (a) in terms of task coverage for the task-based evaluation; and (b) in terms of size for the preference evaluation.
However, we use the largest documented task-based benchmark available for Maltese and enhance it with an initial effort to include open-ended benchmarking.
In general, we emphasise that these issues are common for low-resource research and hence provide a realistic scenario.

\section{Ethical Considerations}
\label{section:ethics}

Any biases present in the data and models used in this work are inherited.
Moreover, we do not align our models against harmful content since this is beyond the scope of this work, so we release these models under a non-commercial license.

We used AI assistants for this work.
For writing, we used them in line with the ACL Policy on Publication Ethics, and limited to ``assistance purely with the language of the paper'' and ``short-form input assistance''.
We also used them for literature searches to complement our manual literature survey for more thorough coverage.
Lastly, we used AI assistants for certain aspects of our code implementations.
In all cases, we verified that the generated writing, sources, and code are valid, often performing significant post-edits to reach the final output.

\section*{Acknowledgments}

This research was conducted as part of the 3M-XL project and financed by Xjenza Malta through the FUSION: R\&I Research Excellence Programme 2025 (REP-2025-012).

\bibliography{anthology-1, anthology-2, custom}

\appendix
\newpage

\section{Korpus Malti}
\label{appendix:korpus_malti}

\begin{figure*}
    \centering
    \includegraphics[width=\linewidth]{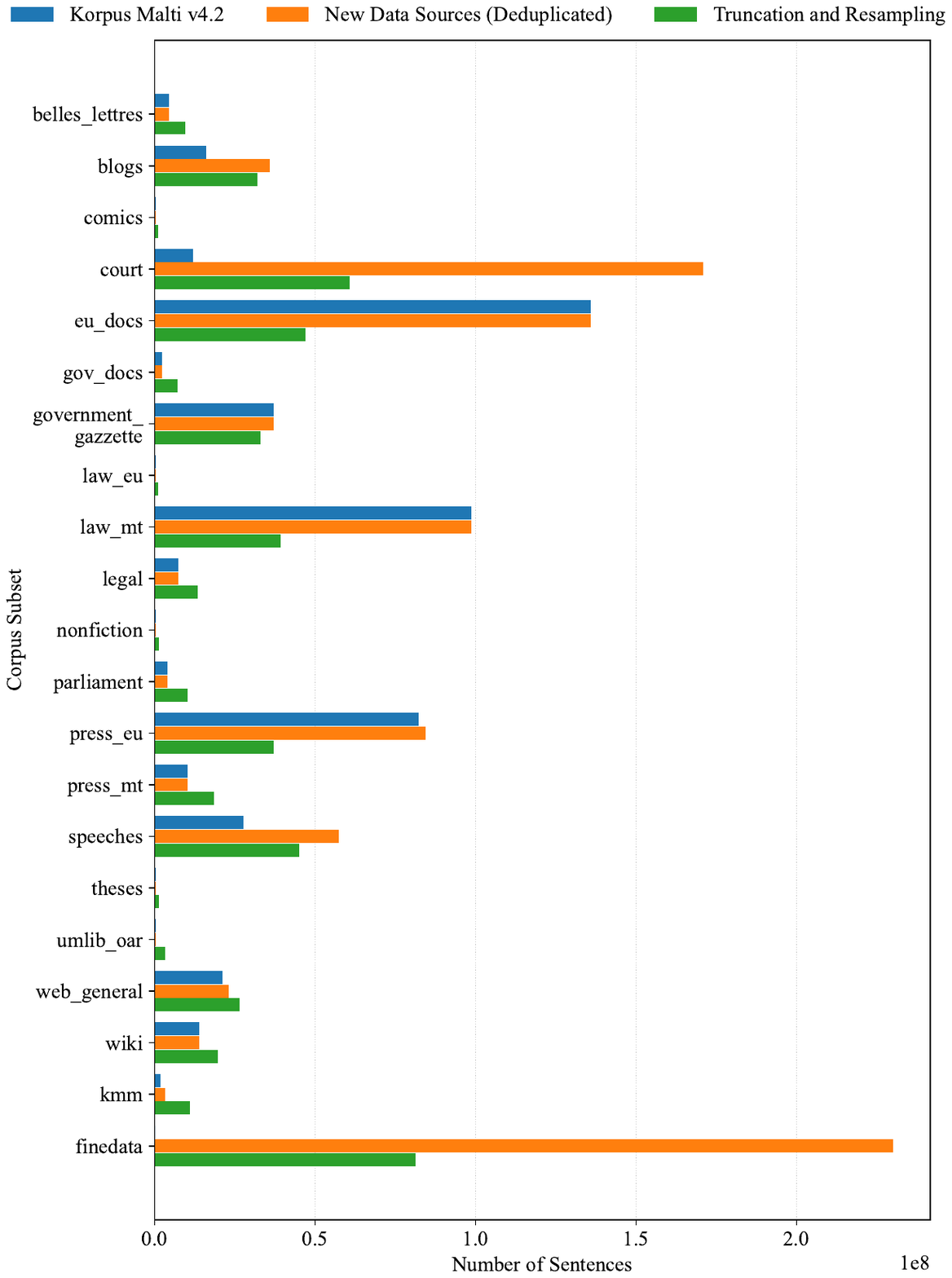}
    \caption{Korpus Malti data distribution.}
    \label{figure:korpus_malti}
\end{figure*}

This section provides some further details for Korpus Malti v4.3 detailed in Section~\ref{section:data_pt}.
Figure~\ref{figure:korpus_malti} shows the corpus data distribution, comparing sentence counts before and after including the new data and after resampling.

\section{Alpaca Data}
\label{appendix:alpaca}

We use \texttt{yahma/alpaca-cleaned}, a cleaned version of the original Alpaca dataset that removes several types of problematic instances, such as hallucinated or incorrect outputs, empty responses, and refusals.
Before machine translation, we apply additional preprocessing to the \texttt{instruction}, \texttt{input}, and \texttt{output} fields.
In particular, we remove leading and trailing whitespace and any instances that would cause the API request to be rejected (e.g. the safety filter).

The dataset is machine-translated using GPT-5.5 (\texttt{version: 2026-04-24}), accessed through Microsoft Azure.
The translation pipeline uses the \texttt{AzureOpenAI} client from OpenAI's Python SDK and the Chat Completions API.
Each Alpaca instance is processed independently in a separate API request; no request-level batching is applied.
The model is instructed to return a JSON object, and the API additionally enforces structured JSON output using \texttt{response\_format={"type": "json\_object"}}.
During JSON serialisation, we ensure UTF-8 encoding so Maltese Unicode characters are retained directly rather than represented as escaped sequences.
We also configure a maximum generation threshold of 272K tokens, although no response reaches this limit.

Figure~\ref{figure:alpaca_prompt} shows the translation prompt.
The model is instructed to translate all English natural-language content in the \texttt{instruction}, \texttt{input}, and \texttt{output} fields into Maltese, while leaving code blocks unchanged.
Each instance is assigned a \texttt{row\_id}, which the model must preserve in its output so every translated instance can be easily mapped back to its original English text.

\input{figures/alpaca_prompt}

The complete translation process cost \$725.89 in Azure credits -- \$74.43 in input tokens and \$651.45 in output tokens.
The resulting Maltese Alpaca dataset contains 51,683 rows and $\sim$8.36M tokens, which corresponds to $\sim$19.45M tokens when tokenised with the \llama{} tokeniser.

We conducted a targeted human evaluation of 100 Alpaca samples.
Three independent native speakers (among the authors) rated each sample using a 0-5 scale, with 5 indicating perfect quality.
We obtained an average rating of $3.95$ with $\sim$71\% of samples rated 4 or higher, indicating high translation quality.
The standard deviation is $0.66$, with most disagreements occurring for samples rated lower than 4.
Our analysis shows that most errors involved incorrect grammar and unnaturalness.
However, we also observed issues with task solvability, as shown in Table~\ref{table:alpaca_analysis}.

\input{tables/alpaca_analysis}

\section{Benchmark Evaluation}
\label{appendix:benchmark_evalutation}

We evaluate models using the zero-shot English prompt templates defined in \citet{micallef-borg-2025-melabenchv1}.
For open models, we additionally apply the chat template used to train a given model.
For closed-source models, we modified the original prompt templates to include additional instructions related to the label set and output formatting, as shown in Figures~\ref{figure:melabench_prompt_closed_model_sentiment_mlt}-\ref{figure:melabench_prompt_closed_model_eurlexsum_mlt}.
Braced expressions (e.g., \texttt{\{\{text\}\}})
are dataset fields that are replaced with actual values during inference.

\input{figures/melabench_prompts_closed_models}

We provide fine-grained results for each task for the language adaptation experiments presented in Section~\ref{section:benchmark}.
The results from Table~\ref{table:results} are shown in full in Tables~\ref{table:results_nlu} and~\ref{table:results_nlg}.

\input{tables/results_nlu}
\input{tables/results_nlg}

\section{Preference Evaluation}
\label{appendix:preference_evaluation}

\paragraph{Response generation}
For locally hosted models, we use greedy decoding and terminate only upon generating the native EOS token.
All local and closed-source models had a maximum generation length of 2048 tokens.

\paragraph{LLM-as-judge}
The eight candidate models produced 28 unique unordered pairs for each question, resulting totalling of 1,960 pairwise judgements over 70 questions.
To mitigate positional bias, we ensure 50\% of responses have their model positions swapped.
We use \gptsol{}\footnote{\texttt{gpt-5.6-sol-2026-07-09}} as the LLM judge through the Azure Chat Completions API.
The reasoning effort is set to \texttt{none} and the maximum completion tokens are set to 16.
Each pairwise judgement is formatted in a single message, detailed in Figure~\ref{figure:llm_judge}.

\input{figures/preferences_llm_prompt}

\paragraph{Human preference}
We provide each annotator with 189 response pairs to judge, along with instructions (see Figure~\ref{figure:human_judge}).
To ensure a fair comparison, the pairs shown to annotators maintain the same model order as the ones used in LLM-as-a-judge.
In total, four annotators rated 10 questions each, 3 of which were common across all annotators, allowing us to compute inter-annotator agreement via Krippendorff's ordinal alpha.
This resulted in 756 pairwise judgements across 31 questions from the CLaS-Bench dataset, out of a total of 70.

\input{figures/preferences_human_instructions}

\end{document}

%% file: tables/finedata.tex
\begin{table}[t]
    \centering
    \begin{tblr}{
        colspec = {Q[l,m]*{3}{X[r,m]}},
        hline{1,2,Z} = {1.5pt},
    }
        \SetColumn{font=\bfseries}
        \SetRow{c,font=\bfseries,rowsep=0pt} Dataset & Total & Reviewed & Kept \\
        FineWeb2 & 14,221 & 2,672 & 751 \\
        FinePDFs & 2,053 & 486 & 466 \\
    \end{tblr}
    \caption{Fine Data Filtering by Base URL}
    \label{table:finedata}
\end{table}

%% file: tables/corpus_normalisation.tex
\providecommand{\reducedstrut}{\strut}

\newcommand{\error}[1]{%
  \begingroup
  \setlength{\fboxsep}{0pt}%
  \colorbox{red!50}{\reducedstrut#1\/}%
  \endgroup
}

\newcommand{\fix}[1]{%
  \begingroup
  \setlength{\fboxsep}{0pt}%
  \colorbox{green!50}{\reducedstrut#1\/}%
  \endgroup
}

\begin{table}[t!]
    \centering
    \begin{tblr}{
        colspec = {*{2}{Q[l,m]}},
        hline{1,2,Z} = {1.5pt},
    }
        \SetRow{c,font=\bfseries,rowsep=0pt} Original & Fixed \\
        \SetCell[c=2]{l,font=\itshape} Accents or apostrophes \\
        \textmaltese{ta\error{\textasciigrave}} & \textmaltese{ta\fix{'}} \\
        \textmaltese{diġ\error{a\textasciigrave}} & \textmaltese{diġ\fix{à}} \\
        \hline
        \SetCell[c=2]{l,font=\itshape} Visually similar characters (Cyrillic characters) \\
        komunit\textrussian{\error{а}} (\textit{Unicode U+0430}) & \textmaltese{komunit\fix{à}} \\
        g\textrussian{\error{ћ}}al (\textit{Unicode U+045B}) & \textmaltese{g\fix{ħ}al} \\
        \hline
        \SetCell[c=2]{l,font=\itshape} Arbitrary character substitutions \\
        \textmaltese{so\error{ð}jali} & \textmaltese{so\fix{ċ}jali} \\
        \textmaltese{\error{ë}imiterju} & \textmaltese{\fix{ċ}imiterju} \\
        \textmaltese{re\error{í}jonali} & \textmaltese{re\fix{ġ}jonali} \\
        \textmaltese{jag\error{ó}mel} & \textmaltese{jag\fix{ħ}mel} \\
        \textmaltese{xo\error{æ}ol} & \textmaltese{xo\fix{għ}ol} \\
        \textmaltese{\error{ú}ball} & \textmaltese{\fix{ż}ball} \\
        \textmaltese{i\error{Ŝ}da} & \textmaltese{i\fix{ż}da} \\
        \hline
        \SetCell[c=2]{l,font=\itshape} Maltese keyboard layout \\
        \textmaltese{\error{\textasciigrave}ens} & \textmaltese{\fix{ċ}ens} \\
        \textmaltese{ji\error{[}i} & \textmaltese{ji\fix{ġ}i} \\
        \textmaltese{ta\error{]}t} & \textmaltese{ta\fix{ħ}t} \\
        \textmaltese{ka\error{\#}} & \textmaltese{ka\fix{ż}} \\
        \textmaltese{ka\error{\textbackslash}} & {ka\fix{ż}} \\
    \end{tblr}
    \caption{Examples of fixes applied due to incorrectly rendered characters in Maltese corpora}
    \label{table:corpus_normalisation}
\end{table}

%% file: tables/deduplication.tex
\begin{table*}
    \centering
    \begin{tblr}{
        colspec = {Q[l,m]Q[r,m]Q[r,m]Q[r,m]},
        hline{1,2,Z} = {1.5pt},
    }
        \SetColumn{font=\bfseries}
        \SetRow{c,font=\bfseries,rowsep=0pt} Dataset & Documents & Sentences & Tokens \\
        Korpus Malti 4.2 & 166,834 & 21,117,805 & 474,841,749 \\
        \hline
        Korpus Malti Mitkellem & 104 & 9,834 & 81,799 \\
        Korpus Malti Mitkellem (deduplicated) & 103 & 9,808 & 81,632 \\
        \hline
        FineWeb2 & 248,647 & 4,512,715 & 123,108,918 \\
        FineWeb2 (deduplicated) & 226,092 & 4,181,643 & 114,043,960 \\
        \hline
        FinePDFs & 148,331 & 11,303,254 & 424,010,644 \\
        FinePDFs (deduplicated) & 114,399 & 8,833,244 & 331,581,303 \\
        \hline
        \SetRow{font=\bfseries,rowsep=0pt} Total & 457,428 & 34,142,500 & 920,548,644 \\
     \end{tblr}
    \caption{Maltese Corpora Deduplication}
    \label{table:deduplication}
\end{table*}

%% file: tables/results.tex
\begin{table}[t]
    \centering
    \begin{talltblr}[
        caption = {
            Zero-shot prompting results on \melabench{} for different base models models with various language adaptation strategies.
            The best scores for each model are shown in \textbf{bold}.
        },
        label = {table:results},
    ]{
        colspec = {Q[l,m] *{3}{X[c,m]}},
        hline{1,2,Z} = {1.5pt},
    }
        \SetColumn{font=\small\bfseries} \SetRow{c,font=\bfseries} Model & \nlu{} & \nlg{} & All \\

        \SetCell[c=4]{l,font=\itshape} \aya{} \\
        Base Model & 47.4 & 36.4 & 41.9 \\
        \melabench{} & \textbf{57.7} & \textbf{39.6} & \textbf{48.7} \\
        \instructall{} & 55.7 & 39.2 & 47.5 \\
        \joint{} & 49.2 & 38.6 & 43.9 \\

        \hline
        \SetCell[c=4]{l,font=\itshape} \llama{} \\
        Base Model & 29.4 & 24.9 & 27.1 \\
        \melabench{} & \textbf{59.8} & 36.3 & \textbf{48.0} \\
        \instructall{} & 58.6 & \textbf{36.9} & 47.8 \\
        \joint{} & 42.0 & 32.7 & 37.4 \\

        \hline
        \SetCell[c=4]{l,font=\itshape} \qwen{} \\
        Base Model & 42.7 & 36.5 & 39.6 \\
        \melabench{} & \textbf{68.0} & \textbf{39.7} & \textbf{53.9} \\
        \instructall{} & 66.6 & 39.1 & 52.8 \\
        \joint{} & 47.0 & 37.1 & 42.0 \\

        \hline
        \SetCell[c=4]{l,font=\itshape} Closed-Source Models \\
        \gptnano{} & 48.2 & 37.4 & 42.8 \\
        \gptsol{} & \textbf{71.3} & \textbf{53.3} & \textbf{62.3} \\
    \end{talltblr}
\end{table}

%% file: tables/preferences.tex
\begin{table}
    \centering
    \begin{talltblr}[
        caption = {
            Preference evaluation using pairwise judgements by LLM and human raters.
        },
        label = {table:preferences},
    ]{
        colspec = {Q[l,m] *{3}{X[r,m]}},
        hline{1,3,Z} = {1.5pt},
    }
        \SetColumn{font=\small\bfseries} \SetRow{c,font=\bfseries} \SetCell[r=2]{} Model & \SetCell[c=2]{c} Pairwise Win Rate \\
        \SetRow{c} & LLM-as-a-judge & Aggregated Human \\

        \SetCell[c=3]{l,font=\itshape} \aya{} \\
        Base Model & 20.2\% & 26.7\% \\
        \melabench{} & 22.9\% & 27.6\% \\

        \hline
        \SetCell[c=3]{l,font=\itshape} \llama{} \\
        \melabench{} & 24.5\% & 14.0\% \\
        \instructall{} & 47.8\% & 63.7\% \\

        \hline
        \SetCell[c=3]{l,font=\itshape} \qwen{} \\
        \melabench{} & 48.2\% & 54.8\% \\
        \instructall{} & 74.5\% & 85.7\% \\

        \hline
        \SetCell[c=3]{l,font=\itshape} Closed-Source Models \\
        \gptnano{} & 62.0\% & 68.3\% \\
        \gptsol{} & 100.0\% & 94.4\% \\
    \end{talltblr}
\end{table}

%% file: figures/alpaca_prompt.tex
\begin{figure*}[t]
    \centering
    \begin{tcolorbox}[
        colback=gray!5!white,
        colframe=gray!80!black,
        title=\textbf{Translation Prompt},
        fonttitle=\bfseries\small,
        fontupper=\small\ttfamily, 
        arc=2mm,
        boxrule=0.5pt,
        left=4pt, right=4pt, top=4pt, bottom=4pt
    ]
    Given the following JSON, translate the `instruction`, `input`, and `output` fields from English to Maltese. Do not translate code blocks. All fields (`instruction`, `input`, `output`) must be translated. All English text must be translated to Maltese. Return in this JSON format: {"data": [{"id": \{\{row\_id\}\}, "instruction": "\{\{maltese\_instruction\}\}", "input": "\{\{maltese\_input\}\}", "output": "\{\{maltese\_output\}\}"}]}
    \end{tcolorbox}
    \caption{Prompt used to translate \alpaca{}.}
    \label{figure:alpaca_prompt}
\end{figure*}

%% file: tables/alpaca_analysis.tex
\begin{table*}[t]
    \centering
    \begin{talltblr}[
        caption = {
            Analysis of the machine translated \alpaca{} data.
        },
        label = {table:alpaca_analysis},
    ]{
        colspec = {*{2}{X[l,t]}},
        hline{1,2,Z} = {1.5pt},
    }
        \SetRow{c,font=\small\bfseries} Original English (\alpaca{}) & Machine-Translated Maltese \\
        
        \SetCell[c=2]{l,font=\itshape} No error to correct in the translated question. \\
        \textbf{Q}: Edit the sentence ``She walking to school'' & \textbf{Q}: Ikkoreġi s-sentenza ``Hija miexja lejn l-iskola.'' \\
        \textbf{A}: She is walking to school. & \textbf{A}: Hija miexja lejn l-iskola. \\
        
        \hline
        \SetCell[c=2]{l,font=\itshape} Not the correct alphabetical order in Maltese (kept the same order as English). \\
        \textbf{Q}: Re-order the following list of elements in an alphabetical order. INPUT: Grapes, Apple, Banana & \textbf{Q}: Irranġa mill-ġdid il-lista ta' elementi li ġejja f'ordni alfabetiku. INPUT: Għeneb, Tuffieħa, Banana \\
        \textbf{A}: Apple, Banana, Grapes & \textbf{A}: Tuffieħa, Banana, Għeneb \\
        
        \hline
        \SetCell[c=2]{l,font=\itshape} Translation corrected across question and answer, but the outcome changed (no duplicate characters). \\
        \textbf{Q}: Given a string, return the characters that occurs only once. INPUT: hello & \textbf{Q}: Mogħtija katina, irritorna l-karattri li jseħħu darba biss. INPUT: bonġu \\
        \textbf{A}: The character that occurs only once in the input string `hello' is `h', `e' and `o'. So the output will be:
        `heo' & \textbf{A}: Il-karattri li jseħħu darba biss fil-katina tal-input `bonġu' huma `b', `o', `n', `ġ' u `u'. Għalhekk l-output ikun: `bonġu' \\
        
        \hline
        \SetCell[c=2]{l,font=\itshape} Literal translation of a name \\
        \textbf{Q}: Given a musical artist and a theme, generate a song title. INPUT: Coldplay, Nature & \textbf{Q}: Mogħti artist mużikali u tema, iġġenera titlu ta’ kanzunetta. INPUT: Coldplay, Natura \\
        \textbf{A}: ``Whispers in the Wild'' & \textbf{A}: ``Tpespisiet fis-Selvaġġ'' \\
    \end{talltblr}
\end{table*}

%% file: figures/melabench_prompts_closed_models.tex
\providecommand{\textcrh}{\ensuremath{\hbar}}

\newcommand{\MelabenchPrompt}[3]{%
    \begin{figure*}
        \centering
        \begin{tcolorbox}[
            colback=gray!5!white,
            colframe=gray!80!black,
            title=\textbf{\texttt{#1} Prompt},
            fonttitle=\bfseries\small,
            fontupper=\small\ttfamily, 
            arc=2mm,
            boxrule=0.5pt,
            left=4pt, right=4pt, top=4pt, bottom=4pt
        ]
        #3
        \end{tcolorbox}
        \caption{MELABench \texttt{#1} prompt used for closed-source models.}
        \label{figure:melabench_prompt_closed_model_#2}
    \end{figure*}
}

\MelabenchPrompt{sentiment\_mlt}{sentiment_mlt}{%
\{\{text\}\}\\
Is the sentiment positive or negative? Reply with exactly one label: negative or positive.\\
Label:
}

\MelabenchPrompt{sib200\_mlt}{sib200_mlt}{%
The topic of the news ``\{\{text\}\}'' is one of: science/technology, travel, politics, sports, health, entertainment, geography.\\
Reply with exactly one label and no explanation.\\
Label:
}

\MelabenchPrompt{taxi1500\_mlt}{taxi1500_mlt}{%
The topic of the verse ``\{\{text\}\}'' is one of: Recommendation, Faith, Description, Sin, Grace, Violence.\\
Reply with exactly one label and no explanation.\\
Label:
}

\MelabenchPrompt{maltese\_news\_categories}{maltese_news_categories}{%
Identify all applicable topics for this Maltese news article:\\
\{\{text\}\}\\[3pt]
Return only a one-line JSON array containing zero or more labels from this exact vocabulary:\\
{}["court", "covid", "culture", "eu", "economy", "education", "entertainment", "environment", "health", "immigration", "international", "opinion", "politics", "religion", "social", "sports", "transport"]\\
Do not add an explanation or any label outside this vocabulary.\\
Topics:
}

\MelabenchPrompt{multieurlex\_mlt}{multieurlex_mlt}{%
Identify all applicable EuroVoc topics for this Maltese legal text:\\
\{\{text\}\}\\[3pt]
Return only a one-line JSON array containing zero or more labels from this exact vocabulary:\\
{}["kwistjonijiet so\.{c}jali", "industrija", "finanzi", "kummer\.{c}", "impri\.{z}a u kompetizzjoni", "relazzjonijiet internazzjonali", "agrikoltura, forestrija u sajd", "produzzjoni, teknolo\.{g}ija u ri\.{c}erka", "trasport", "impjiegi u kundizzjonijiet tax-xog\textcrh{}ol", "politika", "dritt", "edukazzjoni u komunikazzjoni", "organizzazzjonijiet internazzjonali", "ener\.{g}ija", "UNJONI EWROPEA", "xjenza", "prodotti agroalimentari", "\.{g}eografija", "ekonomija", "ambjent"]\\
Do not add an explanation or any label outside this vocabulary.\\
Topics:
}

\MelabenchPrompt{belebele\_mlt}{belebele_mlt}{%
Given the following passage, query, and answer choices, output the letter corresponding to the correct answer.\\
\#\#\#\\
Passage:\\
\{\{flores\_passage\}\}\\
\#\#\#\\
Query:\\
\{\{question.strip()\}\}\\
\#\#\#\\
Choices:\\
(A) \{\{mc\_answer1\}\}\\
(B) \{\{mc\_answer2\}\}\\
(C) \{\{mc\_answer3\}\}\\
(D) \{\{mc\_answer4\}\}\\
\#\#\#\\
Reply with exactly one letter: A, B, C, or D.\\
Answer:
}

\MelabenchPrompt{opus100\_eng-mlt}{opus100_eng-mlt}{%
Translate the following English text faithfully into Maltese. Return only the Maltese translation: no introduction, explanation, label, quotation marks, or other text. English text: \{\{en\}\}
}

\MelabenchPrompt{flores200\_eng-mlt}{flores200_eng-mlt}{%
Translate the following English text faithfully into Maltese. Return only the Maltese translation: no introduction, explanation, label, quotation marks, refusal, or other text. English text: \{\{sentence\_eng\_Latn\}\}
}

\MelabenchPrompt{webnlg\_mlt}{webnlg_mlt}{%
Verbalize the following triples in Maltese. Return only the Maltese verbalization: no explanation, label, quotation marks, or other text. Triples: \{\{modified\_triple\_sets.mtriple\_set[0] \textbar{} join(', ')\}\}
}

\MelabenchPrompt{eurlexsum\_mlt}{eurlexsum_mlt}{%
Write a concise summary in Maltese of the following text. Return only the Maltese summary: no introduction, explanation, label, quotation marks, or other text. Text: \{\{reference\}\}
}

\MelabenchPrompt{maltese\_news\_headlines}{maltese_news_headlines}{%
Write a headline in Maltese for the following news article. Return only the Maltese headline: no introduction, explanation, label, quotation marks, or other text. Article: \{\{text\}\}
}

%% file: tables/results_nlu.tex
\begin{table*}
    \centering
    \footnotesize
    \begin{talltblr}[
        caption = {
            Zero-shot prompting results on MELABench \nlu{} tasks for models with various language adaptation strategies.
            The best scores for each model are shown in \textbf{bold}.
        },
        label = {table:results_nlu},
    ]{
        colspec = {Q[l,m] *{6}{X[c,m]}},
        hline{1,3,Z} = {1.5pt},
    }
        \SetRow{c,font=\bfseries} \SetColumn{font=\bfseries} \SetCell[r=2]{} Input & Sentiment & SIB-200 & Taxi1500 & News Categories & Multi-EURLex & Belebele \\
        \SetRow{c} & Macro-F1 & Macro-F1 & Macro-F1 & Macro-F1 & Macro-F1 & Accuracy \\

        \SetCell[c=7]{l,font=\itshape} \aya{} \\
        Base Model & 78.1 & 50.2 & \textbf{29.5} & 31.5 & 18.5 & \textbf{76.6} \\
        \melabench{} & \textbf{79.9} & \textbf{72.9} & 26.9 & \textbf{48.9} & \textbf{44.8} & 72.8 \\
        \instructall{} & 77.4 & 68.3 & 25.7 & 45.8 & 43.9 & 73.2 \\
        \joint{} & 78.1 & 60.0 & 16.0 & 39.2 & 32.0 & 70.2 \\

        \hline
        \SetCell[c=7]{l,font=\itshape} \llama{} \\
        Base Model & 77.4 & 25.8 & 6.3 & 23.9 & 15.3 & 27.7 \\
        \melabench{} & 73.4 & \textbf{80.4} & \textbf{51.4} & \textbf{48.6} & 47.5 & \textbf{57.4} \\
        \instructall{} & \textbf{79.9} & 77.4 & 42.2 & \textbf{48.6} & \textbf{48.9} & 54.9 \\
        \joint{} & 77.1 & 39.5 & 18.9 & 39.2 & 28.3 & 48.9 \\

        \hline
        \SetCell[c=7]{l,font=\itshape} \qwen{} \\
        Base Model & 76.8 & 46.0 & 19.8 & 12.6 & 15.1 & 86.1 \\
        \melabench{} & 78.7 & \textbf{83.1} & \textbf{62.8} & \textbf{49.7} & \textbf{49.5} & 84.2 \\
        \instructall{} & \textbf{79.6} & 80.0 & 60.6 & 45.5 & 47.1 & \textbf{86.7} \\
        \joint{} & 76.8 & 45.9 & 9.2 & 34.6 & 33.4 & 81.8 \\

        \hline
        \SetCell[c=7]{l,font=\itshape} \qwensmall{} \\
        Base Model & 76.3 & 11.5 & 7.0 & 7.2 & 15.4 & 71.1 \\
        \melabench{} & 74.0 & 79.1 & 53.8 & 48.7 & \textbf{49.3} & 68.2 \\
        \instructall{} & 75.1 & \textbf{80.0} & \textbf{57.8} & \textbf{48.8} & 47.5 & \textbf{79.4} \\
        \joint{} & \textbf{78.9} & 36.2 & 19.1 & 34.9 & 29.1 & 72.2 \\

        \hline
        \SetCell[c=7]{l,font=\itshape} \qwentiny{} \\
        Base Model & 64.4 & 6.4 & 4.2 & 1.8 & 11.4 & \textbf{38.1} \\
        \melabench{} & 63.8 & 58.5 & \textbf{23.3} & \textbf{41.2} & \textbf{40.1} & 29.9 \\
        \instructall{} & \textbf{67.9} & \textbf{61.8} & 15.2 & 37.2 & 30.7 & 28.4 \\
        \joint{} & 54.6 & 7.5 & 4.2 & 19.0 & 12.1 & 25.9 \\

        \hline
        \SetCell[c=7]{l,font=\itshape} Closed-Source Models \\
        \gptnano{} & 52.1 & 76.9 & 37.3 & 31.1 & 36.8 & 55.0 \\
        \gptsol{} & \textbf{87.8} & \textbf{89.5} & \textbf{66.8} & \textbf{36.1} & \textbf{52.3} & \textbf{95.2} \\
    \end{talltblr}
\end{table*}

%% file: tables/results_nlg.tex
\begin{table*}
    \centering
    \footnotesize
    \begin{talltblr}[
        caption = {
            Zero-shot prompting results on MELABench \nlg{} tasks for models with various language adaptation strategies.
            The best scores for each model are shown in \textbf{bold}.
        },
        label = {table:results_nlg},
    ]{
        colspec = {Q[l,m] *{5}{X[c,m]}},
        hline{1,3,Z} = {1.5pt},
    }
        \SetRow{c,font=\bfseries} \SetColumn{font=\bfseries} \SetCell[r=2]{} Input & OPUS-100 & Flores-200 & WebNLG & EUR-Lex-Sum & News Headlines \\
        \SetRow{c} & ChrF & ChrF & ChrF & Rouge-L & Rouge-L \\
        
        \SetCell[c=6]{l,font=\itshape} \aya{} \\
        Base Model & 56.6 & 52.3 & 37.7 & \textbf{7.7} & 27.6 \\
        \melabench{} & \textbf{64.3} & \textbf{56.1} & \textbf{43.4} & 0.7 & \textbf{33.8} \\
        \instructall{} & 63.7 & 55.7 & 42.6 & 0.9 & 33.3 \\
        \joint{} & 62.6 & 55.9 & 40.5 & 1.8 & 32.5 \\

        \hline
        \SetCell[c=6]{l,font=\itshape} \llama{} \\
        Base Model & 41.8 & 42.3 & 7.8 & \textbf{7.1} & 25.3 \\
        \melabench{} & \textbf{60.2} & 46.0 & \textbf{43.5} & 1.4 & \textbf{30.3} \\
        \instructall{} & 59.1 & \textbf{48.1} & 42.8 & 4.7 & 29.8 \\
        \joint{} & 50.1 & 43.5 & 40.0 & 3.1 & 27.0 \\

        \hline
        \SetCell[c=6]{l,font=\itshape} \qwen{} \\
        Base Model & 59.7 & 52.5 & 41.3 & 2.7 & 26.1 \\
        \melabench{} & \textbf{67.1} & \textbf{54.0} & 42.8 & 2.2 & \textbf{32.4} \\
        \instructall{} & 65.8 & 53.8 & 42.4 & 1.9 & 31.4 \\
        \joint{} & 58.5 & 49.6 & \textbf{45.8} & \textbf{4.2} & 27.4 \\

        \hline
        \SetCell[c=6]{l,font=\itshape} \qwensmall{} \\
        Base Model & 53.7 & 44.6 & 35.6 & \textbf{3.3} & 25.2 \\
        \melabench{} & \textbf{64.3} & 48.2 & \textbf{41.4} & 2.6 & 30.3 \\
        \instructall{} & 62.7 & \textbf{49.3} & 40.7 & 1.3 & \textbf{30.4} \\
        \joint{} & 51.3 & 41.8 & 40.9 & 2.9 & 24.4 \\

        \hline
        \SetCell[c=6]{l,font=\itshape} \qwentiny{} \\
        Base Model & 19.5 & 15.1 & 27.0 & \textbf{5.2} & 14.9 \\
        \melabench{} & \textbf{48.1} & \textbf{30.9} & \textbf{35.2} & 2.3 & \textbf{23.9} \\
        \instructall{} & 41.5 & 26.8 & 32.8 & 1.9 & 22.5 \\
        \joint{} & 15.0 & 11.9 & 19.9 & 6.0 & 14.9 \\

        \hline
        \SetCell[c=6]{l,font=\itshape} Closed-Source Models \\
        \gptnano{} & 53.9 & 51.2 & 25.4 & \textbf{14.7} & 31.2 \\
        \gptsol{} & \textbf{74.1} & \textbf{72.0} & \textbf{57.4} & 12.0 & \textbf{33.2} \\
    \end{talltblr}
\end{table*}

%% file: figures/preferences_llm_prompt.tex
\begin{figure*}[t]
    \centering
    \begin{tcolorbox}[
        colback=gray!5!white,
        colframe=gray!75!black,
        title=\textbf{LLM-as-judge System Prompt},
        fonttitle=\bfseries\small,
        fontupper=\small\ttfamily,
        arc=2mm,
        boxrule=0.5pt,
    ]
    Please act as an impartial judge and evaluate the quality of the responses provided by two AI assistants to the user question displayed below. The language is Maltese. You should choose the assistant that follows the user's instructions and answers the user's question better. Your evaluation should consider factors such as the helpfulness, relevance, accuracy, depth, creativity, and level of detail of their responses. Avoid any position biases and ensure that the order in which the responses are presented does not influence your decision. Do not allow the length of the responses to influence your evaluation. Do not favour particular assistant names. Be as objective as possible. Your response must consist of exactly one letter: output "A" if Assistant A is better, "B" if Assistant B is better, and "C" for a tie.
    \\\\\hfill
    Prompt: \\\hfill
    [[model\_prompt]]
    \\\hfill\\\hfill
    Model A:\\\hfill
    [[model\_a\_response]]
    \\\hfill\\\hfill
    Model B:\\\hfill
    [[model\_b\_response]]
    \\\hfill
    \end{tcolorbox}
    \caption{System prompt used \gptsol{} preference evaluation.}
    \label{figure:llm_judge}
\end{figure*}

%% file: figures/preferences_human_instructions.tex
\begin{figure*}[t]
    \centering
    \begin{tcolorbox}[
        colback=gray!5!white,
        colframe=gray!80!black,
        title=\textbf{Annotator Instructions},
        fonttitle=\bfseries\small,
        fontupper=\small\ttfamily,
        arc=2mm,
        boxrule=0.5pt,
    ]
    For each comparison, read the Maltese question and both responses. Choose exactly one checkbox: Model A wins, Model B wins, or Tie. Do not infer model identity from wording. The pair ID is only an opaque reference for later matching.
    \end{tcolorbox}
    \caption{Annotation instructions used for human preference evaluation.}
    \label{figure:human_judge}
\end{figure*}